\documentclass[10pt,twocolumn,letterpaper]{article}

\usepackage[pagenumbers]{cvpr}
\usepackage{amsthm,amsxtra,mathtools}
\usepackage[T1]{fontenc}
\usepackage{microtype}
\usepackage{placeins,float}
\usepackage{xcolor}

\newsavebox{\tablebox}
\newcommand{\fittable}[1]{%
  \sbox{\tablebox}{#1}%
  \ifdim\wd\tablebox>\linewidth
    \resizebox{\linewidth}{!}{\usebox{\tablebox}}%
  \else
    \usebox{\tablebox}%
  \fi
}
\numberwithin{equation}{section}
\definecolor{cvprblue}{rgb}{0.21,0.49,0.74}
\usepackage[pagebackref,breaklinks,colorlinks,allcolors=cvprblue,hypertexnames=false]{hyperref}
\def\confName{CVPR}
\def\confYear{2027}

\title{GlimpseBC: Learning Saccadic Visual Policies from Global View Demonstrations}
\author{
Ijay Narang\thanks{Most of this work was done while visiting Princeton Visual \& Learning Lab.}\\
Georgia Institute of Technology\\
{\tt\small inarang3@gatech.edu}
\and
Jia Deng\\
Princeton University\\
{\tt\small jiadeng@princeton.edu}
}

\begin{document}
\raggedbottom
\maketitle
\begin{abstract}
Visual policies often process entire camera frames at every step, despite only small regions being relevant to control. In this paper, we study behavioral cloning subject to a hard pixel constraint. We introduce GlimpseBC, a simple learning algorithm in which a model jointly learns where to look and what to do from offline global view trajectories. Our model uses a differentiable crop to learn where to look from full-frame trajectories during training and a hard crop during inference, ensuring that it cannot access full-frame observations. On RoboMimic and Push-T, our models are competitive with full-frame policies (with comparable architecture) while reducing the computational cost in both training and inference. We additionally use the LIBERO-Spatial benchmark to study where narrow glimpses struggle. Code is available at \url{https://github.com/ijay-narang/GlimpseBC}
\end{abstract}

\section{Introduction}

Many visual-policy architectures process entire camera frames uniformly at every control step. This full-frame processing can be costly in applications constrained by computation, power consumption, or perception latency \cite{Sze2017,Loquercio2021,thavamani2021fovea}.

A substantial body of work therefore seeks to allocate visual resources selectively rather than uniformly across a scene \cite{Bajcsy1988,Ballard1991}. One family of approaches draws inspiration from saccades---the rapid eye movements through which humans acquire task-relevant visual information. Saccadic models similarly process a sequence of small, selected glimpses rather than the entire visual field \cite{mnih2014ram,rangrej2022consistency,rangrej2023glitr}.

Existing approaches to selective vision in behavioral cloning (BC) often supervise visual selection with recorded human gaze \cite{chuang2025lookfocusact}. Furthermore, though recent methods learn visual relevance from action demonstrations, they permit some form of global context when deciding where to look \cite{zhuang2026seeker,kerr2025eyerobot}. 

We instead study BC under a hard pixel constraint: the policy receives neither fixation annotations during training nor full-frame observations at inference. This setting offers two practical benefits. First, because it requires only standard demonstrations consisting of global-view observations and expert actions, it needs no gaze-tracking hardware or additional data collection, and applies directly to existing BC datasets and pipelines. Second, because the policy never consults the full frame at deployment, its reduction in visual computation is guaranteed rather than offset by a global processing pass. The cost of these benefits is that the model must learn where to look only from its previously observed glimpses.

\begin{figure*}[t]
    \centering
    \includegraphics[width=0.75\textwidth]{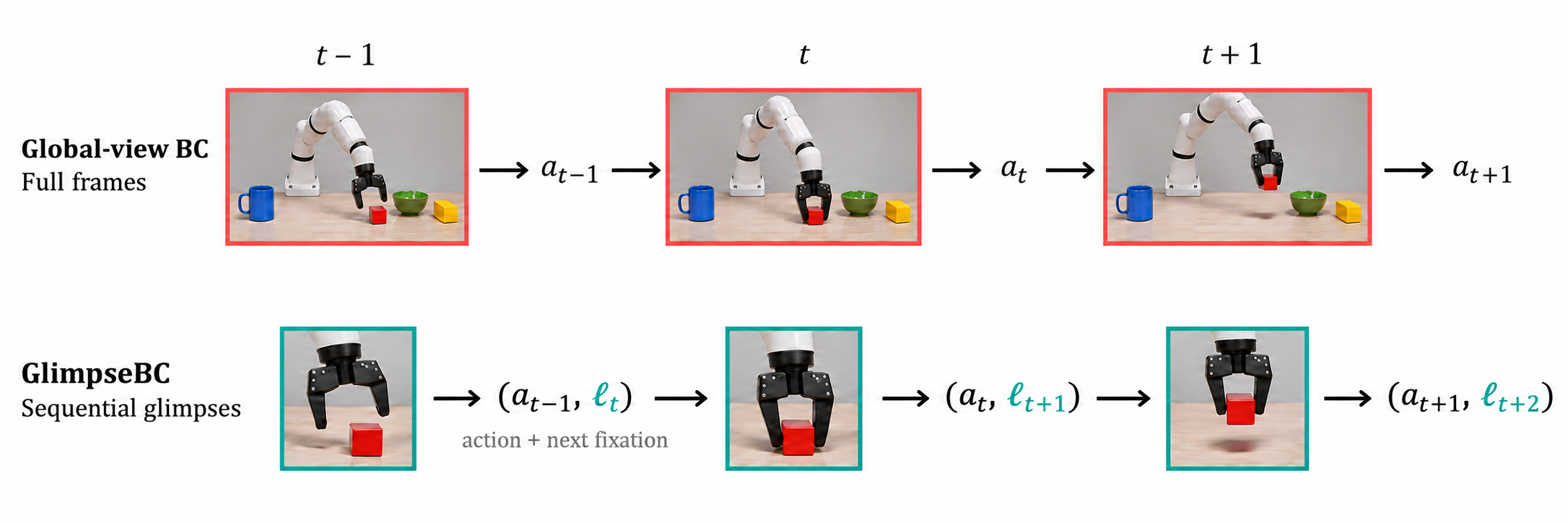}
    \caption{Global-view behavioral cloning versus glimpse-based control.
    Global-view BC processes full camera frames at each step. GlimpseBC instead
    observes local crops, using its glimpse history to select the next fixation
    \(\ell_{t+1}\) while predicting the control action \(a_t\). The key challenge is that GlimpseBC must learn how to predict the next glimpse solely from global-view demonstrations and expert actions.}
    \label{fig:visual_access}
\end{figure*}

Related work in image classification and video recognition offer several methods to learn where to look without fixation demonstrations. One approach is to treat glimpse selection as a sequential decision problem and optimize it with reinforcement learning \cite{mnih2014ram}. Another is to simplify the optimization of hard attention through staged training \cite{elsayed2019saccader}. A further strategy is to use a full-frame teacher to supervise a glimpse-only student, as in GliTr \cite{rangrej2023glitr}. As these strategies were developed primarily for recognition and video prediction, it is unclear which of these ideas would work in the BC setting. This motivates the following question:

\medskip

{\centering
\emph{Under behavior cloning, how should a model learn where to look from global-view demonstrations?}
\par}

\medskip
Learning where to look is challenging because selecting a hard image crop is a discrete decision and therefore not directly differentiable. Surprisingly, we find that in the behavioral-cloning setting, a simple differentiable relaxation is sufficient. In GlimpseBC, we replace the hard crop with a differentiable sampler during training, allowing the standard behavioral-cloning loss to jointly learn both where to look and what action to take. At inference, we restore the hard crop, so the deployed policy observes only the selected image region. Despite its simplicity, GlimpseBC also outperforms an adaptation of GliTr, a state-of-the-art saccadic model for online video action prediction, on several behavioral-cloning tasks.

Though GlimpseBC is often effective, it can struggle when the visual budget becomes very small. The key difficulty is that, if a narrow crop initially misses the action-relevant region, the action loss indicates that the prediction is incorrect but provides little information about where the crop should move. The second ingredient of GlimpseBC is therefore field-of-view annealing, which begins training with a broader crop and gradually shrinks it to the target deployment size. This improves the optimization of narrow glimpses while leaving the inference-time visual budget unchanged.

Because robotic systems often operate under constrained visual and computational budgets, we evaluate GlimpseBC on three robotic manipulation benchmarks. We use four tasks from RoboMimic, the Push-T task, and ten tasks from LIBERO-Spatial and compare against full-frame policies, fixed-crop policies, and GliTr. GlimpseBC consistently outperforms GliTr on RoboMimic and Push-T, while the results on LIBERO-Spatial are mixed. At moderate crop sizes, it also matches or exceeds comparable full-frame policies on several tasks while reducing computation during both training and inference. We additionally provide ablations on the downstream policy architecture, sampling geometry, and visual budget.

\section{Related work}

\paragraph{Selective vision in imitation learning.}
Several imitation-learning methods use recorded human gaze to supervise where
a policy should attend
\cite{zhang2018agil,saran2021gaze,kim2020humangaze,kim2021gazedual,
kim2022memorygaze,chuang2025lookfocusact}. Pal et al. compare an attention model
trained with human gaze against one learned jointly with a driving policy
\cite{pal2018visualattentionbc}. Seeker learns regions of interest
from action supervision, but predicts them from frozen features of the current
full image \cite{zhuang2026seeker}. EyeRobot learns a gaze policy through
reinforcement learning in a rendering environment constructed from
demonstrations recorded with a 360-degree camera \cite{kerr2025eyerobot}. 

GlimpseBC instead needs none of gaze labels, current-frame global features, or
a reconstructed environment and learns solely from full frame demonstrations.

\paragraph{Hard attention for image tasks.}
Hard-attention models process a sequence of selected image regions. RAM
utilized a recurrent architecture, in which a policy selects
multi-resolution glimpses, updates a hidden state, and predicts its next
fixation \cite{mnih2014ram}. Ba et al. extended this approach to weakly
supervised multiple-object recognition \cite{ba2015multiple}. Later work
improves the training and scalability of hard-attention models
\cite{elsayed2019saccader,papadopoulos2021hardattention,
rangrej2021probabilistic,wang2020glancefocus}. Other approaches enforce
consistency across sequential glimpses \cite{rangrej2022consistency} or use
reinforcement learning to select glimpses with variable position and scale
\cite{pardyl2024adaglimpse}. These papers focus mainly on recognition from
image-level labels rather than behavioral cloning from expert actions.

\paragraph{Adaptive visual computation for images and video.}
Spatial transformer networks introduced a differentiable module for learning spatial transformations of an input feature map \cite{jaderberg2015spatial}. AdaFocus V2 uses a related differentiable interpolation operation to train patch selection for video recognition \cite{wang2022adafocusv2}. FOVEA resamples high-resolution images into smaller canvases for object detection \cite{thavamani2021fovea}, while SaccadeCam redistributes spatial resolution under a fixed camera bandwidth \cite{tilmon2021saccadecam}. Policy-based foveated imaging similarly learns
task-aware pixel acquisition \cite{xiao2026policyfoveated}. These approaches
either access a broad current observation before selecting a region or distribute
sensing capacity across the current field of view. 

GlimpseBC instead selects its next crop only from the glimpses observed so far. While GlimpseBC uses a similar differentiable-sampling idea, its use is different. In particular, we utilize it to show that in behavioral cloning, the per-timestep action loss alone is sufficient to train it under a strict glimpse-only inference constraint.

Related approaches allocate computation across the spatial and temporal dimensions of video. Some use soft attention across frames
\cite{sharma2016visualattention} or restrict expensive processing to selected
regions. AdaFocus and its extensions learn where and when to apply computation
\cite{wang2021adafocus,wang2022adafocusv3,wang2024uniadafocus}. Related methods
use recurrent, reinforcement-learned, or glance-and-focus attention
\cite{chen2020learning,huang2022glancefocusnetworks,wang2017better}, as well as
adaptive spatio-temporal sampling or pose-guided selection
\cite{mac2022efficient,baradel2017posebased,das2019where}. 

\paragraph{Constrained video models.}
Some video models explicitly limit what the model observes. Yeung et al. train
a recurrent action detector to select which frames to process
\cite{yeung2016frameglimpses}; this restricts temporal access, but each selected
observation remains a complete frame. Glimpse Clouds instead tracks sparse,
activity-relevant points over time using recurrent workers and external memory
\cite{baradel2018glimpseclouds}.

GliTr \cite{rangrej2023glitr}, the closest method to our work, also selects glimpses only from past glimpses, but trains its fixation policy by matching a full-frame
teacher's features and predictions. GlimpseBC instead trains it jointly with
the action policy from the behavioral-cloning objective.

\section{GlimpseBC}
\label{sec:method}

\begin{figure*}[t]
    \centering
    \includegraphics[width=\linewidth]{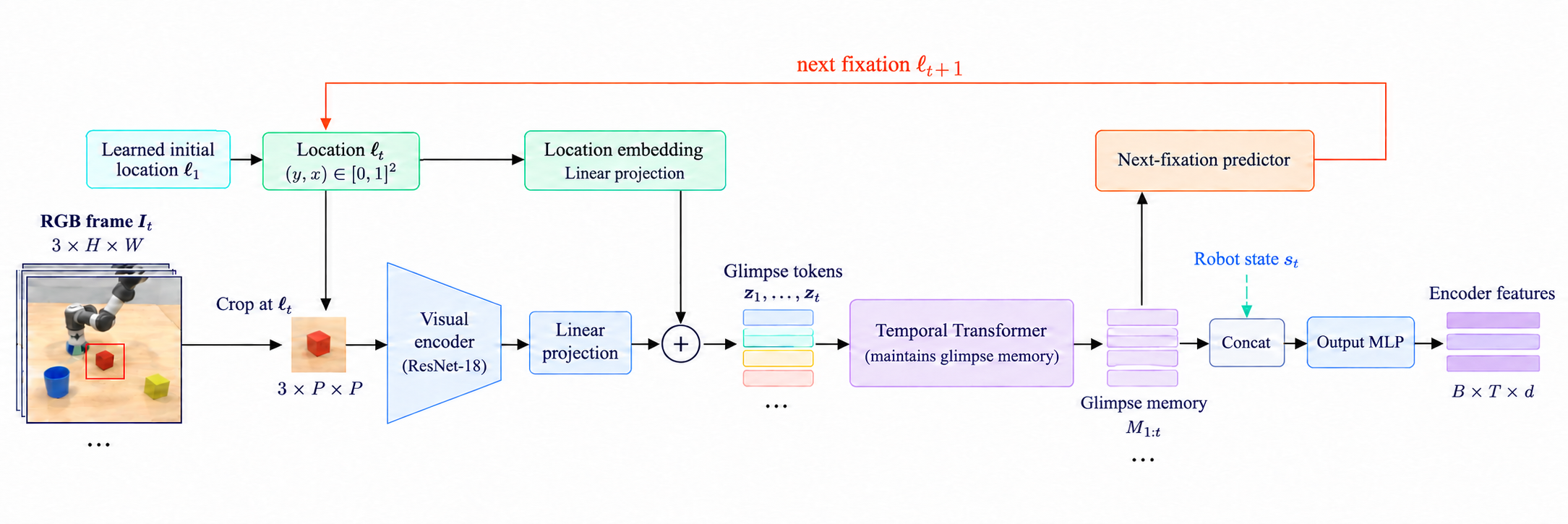}
    \caption{GlimpseBC encoder. At timestep \(t\), the action \(a_t\) and next
    fixation \(\ell_{t+1}\) depend only on the observed prefix
    \((z_1,\ldots,z_t)\).}
    \label{fig:glimpsebc}
\end{figure*}

\subsection{Architecture}
GlimpseBC consists of two learned components: a fixation predictor that determines where to look and an action policy that predicts the expert action from the resulting visual representation. Because GlimpseBC only modifies the visual encoder, it can be paired with different downstream action-policy architectures.

Indeed, the underlying idea of the GlimpseBC encoder is to replace the standard full-frame visual encoder with a saccadic encoder that retains information from previously observed glimpses. At timestep \(t\), the model selects a normalized fixation location \(\ell_t \in [0,1]^2\), which specifies the crop's top-left corner, and extracts a \(P \times P\) crop from the current RGB frame \(I_t\). We denote this crop by $x_t = C(I_t,\ell_t).$

We encode \(x_t\) with a ResNet-18 and linearly project the resulting feature to the encoder dimension \(d\). We separately project the fixation location \(\ell_t\) into the same dimension and add the two representations to form the glimpse token
\begin{equation}
    z_t
    =
    W_{\mathrm{img}} f_{\mathrm{ResNet}}(x_t)
    +
    W_{\mathrm{loc}}\ell_t
    \in \mathbb{R}^{d}.
\end{equation}

To retain information across timesteps within the current observation window, we process the accumulated glimpse tokens with a temporal Transformer:
\begin{equation}
    M_{1:t}
    =
    \mathcal{T}(z_1,\ldots,z_t)
    =
    (m_1,\ldots,m_t)
\end{equation}
so that at timestep \(t\), the Transformer operates only on the observed prefix \(z_{1:t}\). The encoder uses this visual memory both to determine the next glimpse and to form the representation used for action prediction. For action prediction, we concatenate the current Transformer representation from each camera with an encoding of the corresponding low-dimensional robot state \(s_t\). The output MLP then produces the observation feature supplied to the downstream action policy
\begin{equation}
\begin{aligned}
    e_t
    &=
    g_{\mathrm{out}}
    \left(
        \left[
            \operatorname*{concat}_{\mathrm{cameras}}(m_t)\,;\,f_{\mathrm{state}}(s_t)
        \right]
    \right), \\
    \hat{\mathbf{a}} &= \pi(e_{1:t}).
\end{aligned}
\end{equation}

For each camera, the model begins from a learned initial fixation and predicts subsequent fixations from the latest memory token given by $\ell_{t+1} = g_{\mathrm{loc}}(m_t)$ where the location head $g_{\mathrm{loc}}$ consists of layer normalization and a two-layer MLP with a GELU activation and final sigmoid. The complete architecture is depicted in Figure~\ref{fig:glimpsebc}.

\subsection{Training} 

We train the GlimpseBC encoder and downstream action policy jointly using the policy's usual behavioral-cloning objective:
\begin{equation}
    \mathcal{L}_{\mathrm{GlimpseBC}}(\theta,\phi)
    =
    \mathcal{L}_{\mathrm{BC}}
    \left(
        \pi_{\phi}(E_{\theta}(o)),
        \mathbf{a}^{\star}
    \right).
\end{equation}
Here, $E_{\theta}$ is the GlimpseBC encoder and $\pi_{\phi}$ is the downstream action policy. As we instantiate GlimpseBC with RNN and ChiUNet~\cite{chi2023diffusionpolicy} policies, we use their respective action-regression and conditional flow-matching~\cite{lipman2023flowmatching} losses:
\begin{equation}
\mathcal{L}_{\mathrm{BC}}=
\begin{cases}
\mathbb{E}\!\left[\|\pi_{\phi}(z)-\mathbf{a}^{\star}\|_2^2\right],
& \text{RNN},\\[3pt]
\mathbb{E}\!\left[\|v_{\phi}(\mathbf{a}_{\tau},\tau,z)-(\mathbf{a}^{\star}-\boldsymbol{\epsilon})\|_2^2\right],
& \text{ChiUNet},
\end{cases}
\end{equation}
where $z=E_{\theta}(o)$, $\mathbf{a}_{\tau}=(1-\tau)\boldsymbol{\epsilon}+\tau\mathbf{a}^{\star}$, $\tau\sim\mathcal{U}[0,1]$, and $\boldsymbol{\epsilon}\sim\mathcal{N}(0,I)$. Here, \(v_{\phi}\) is the ChiUNet velocity field conditioned on the GlimpseBC representation \(E_{\theta}(o)\).

During training, we maintain exponential-moving-average copies of the encoder and policy weights with decay $0.995$ for evaluation.

\paragraph{Differentiable glimpse extraction.}
To learn where to look using the behavioral-cloning objective, the crop operation must be differentiable with respect to the predicted fixation. Let
\(I_t\in\mathbb{R}^{3\times H\times W}\) be the current image,
\(\ell_t=(\ell_t^y,\ell_t^x)\in[0,1]^2\) the normalized top-left crop location, \(S\) the width of the source region, and \(P\) the output patch width. The corresponding top-left image coordinates are
\begin{equation}
u_t=\ell_t^y(H-S),
\qquad
v_t=\ell_t^x(W-S).
\end{equation}
We place a regular \(P\times P\) sampling grid over the resulting
\(S\times S\) source region. Each output pixel is obtained by bilinearly interpolating the neighboring pixels of the original image:
\begin{equation}
\begin{aligned}
x_t[c,i,j]
&=
\sum_{p,q}
I_t[c,p,q]\,
\kappa(p-y_{ij})\,
\kappa(q-x_{ij}), \\
\kappa(r)&=\max(0,1-|r|),
\end{aligned}
\end{equation}
where \((y_{ij},x_{ij})\) denotes the continuous image coordinate associated with output position \((i,j)\). Because these sampling coordinates vary continuously with \(\ell_t\), the action loss provides a gradient to the fixation predictor.

\paragraph{Field of view annealing.}
Small crops can provide weak early gradients when an inaccurate initial fixation
excludes the evidence needed to predict the action. We therefore begin with a
wider source region of width \(S_0\) and contract it to the target width \(S_T=P\).
At training step \(k\),
\begin{equation}
S_k
=
S_0
\left(
\frac{P}{S_0}
\right)^{\min(k/K,1)},
\end{equation}
where \(K\) is the annealing duration. Each \(S_k\times S_k\) region is resampled
to \(P\times P\), keeping the encoder input fixed while visual context narrows.
The schedule therefore provides broad context early and progressively requires
the model to localize task-relevant regions.
We let \(k\) count optimizer updates and set \(K=100{,}000\) within \(200{,}000\)
total updates, after which \(S_k=P\).

\section{Experiments}
\label{sec:experiments}

We evaluate GlimpseBC on three datasets: RoboMimic, Push-T, and LIBERO-Spatial.

\begin{enumerate}
    \item \textbf{RoboMimic.}
    RoboMimic~\cite{Mandlekar2021} provides manipulation demonstrations for
    imitation learning and offline reinforcement learning. We use Lift, Can,
    Square, and Tool Hang. Performance is episodic success rate over 100
    evaluation episodes.

    \item \textbf{Push-T.}
    Push-T~\cite{Florence2022} requires a circular end-effector to push a
    T-shaped object into a target pose. We report normalized peak overlap: the
    maximum over an episode of the T's coverage of the target region, divided
    by the 95\% success threshold and clipped to 1~\cite{chi2023diffusionpolicy},
    averaged over 100 evaluation episodes.
    
    \item \textbf{LIBERO-Spatial.}
    LIBERO-Spatial~\cite{Liu2023} contains ten manipulation tasks that vary the
    spatial arrangement of the objects. Each task requires the robot to place a
    black bowl on a plate in a cluttered scene. Performance is episodic success
    rate over 50 evaluation episodes per task.
\end{enumerate}

RoboMimic and Push-T are our primary benchmarks, on which we run the full set of comparisons. We use LIBERO-Spatial as a secondary, more cluttered
setting to probe where narrow glimpses fail and to study field-of-view annealing. The experiments below include the full-frame baselines, use 200{,}000 updates, batch size 32, and training seed 0. Additional multi-seed evaluations are reported in Appendix~\ref{app:multiseed}.

\subsection{Does GlimpseBC learn where to look?}

To evaluate whether GlimpseBC learns where to look, we compare it against a policy where the visual input is a fixed, centered crop, but otherwise identical to GlimpseBC (it has the same crop size, downstream action policy, training budget, evaluation protocol). This comparison is presented in Table~\ref{tab:fixed_learned_chiunet_summary}.

\begin{table}[!htbp]
\centering
\caption{Fixed center-crop versus GlimpseBC with nine-step ChiUNet. RoboMimic
reports success rate (\%) and Push-T reports normalized overlap (\%). Complete 9/3/1 sampling-step flow matching results appear in Appendix~\ref{app:chiunet}.}
\label{tab:fixed_learned_chiunet_summary}
\setlength{\tabcolsep}{3.8pt}
\small

\begin{tabular*}{\linewidth}{@{\extracolsep{\fill}}llrrrrr@{}}
\toprule
Method & Crop & Can & Lift & Square & Tool Hang & Push-T \\
\midrule
Fixed center & 32 px & 67 & 100 & 31 & 40 & 52.29 \\
GlimpseBC & 32 px & 99 & 100 & 88 & 62 & 70.63 \\
\addlinespace
Fixed center & 48 px & 82 & 100 & 73 & 36 & 62.12 \\
GlimpseBC & 48 px & 96 & 100 & 91 & 38 & 79.31 \\
\addlinespace
Fixed center & 64 px & 96 & 100 & 88 & 32 & 58.68 \\
GlimpseBC & 64 px & 98 & 100 & 91 & 44 & 65.88 \\
\bottomrule
\end{tabular*}

\end{table}

Across the 15 tasks and crop-size settings, GlimpseBC has a higher performance in 12 of them and matches the fixed crop in 3. The largest gains occur at 32 pixels, where Can improves from 67 to 99, Square from 31 to 88, and Tool Hang from 40 to 62. As crop size decreases, the gap between GlimpseBC and fixed center increases. This trend is intuitive: when a crop is large, it may capture task-relevant information even at a fixed location. As the crop shrinks, choosing the right part of the scene becomes more important, making learned fixation more valuable under tighter visual constraints.

\subsection{How does GlimpseBC perform against full-frame and prior work baselines?}

Table~\ref{tab:glitr_glimpsebc_comparison} compares the complete GlimpseBC and GliTr systems at the same crop sizes. To make this comparison, we use the official GliTr implementation and make only the minimal changes needed to apply it to behavioral cloning: expert actions replace video-class labels as the prediction target, and the input and output interfaces are adjusted to each benchmark. We otherwise keep GliTr's teacher--student design, sequential glimpse selection, spatial and temporal consistency objectives, and training pipeline. The teacher observes the full frame, while the student selects each new crop from its previous glimpses. We evaluate the final checkpoint at crop widths of 32, 48, and 64 pixels (Table \ref{tab:glitr_glimpsebc_comparison}). 

\begin{table*}[!tp]
\centering
\caption{RoboMimic and LIBERO-Spatial report success (\%). Push-T reports normalized overlap (\%). Task-level results are in Tables~\ref{tab:full-frame-chiunet-results}, \ref{tab:libero_fixed_matrix}, and~\ref{tab:glitr-libero-spatial}. Additional multi-seed evaluations of the full-frame RNN baselines and 32-pixel LIBERO RNN GlimpseBC setting appear in Appendix~\ref{app:multiseed}.}
\label{tab:glitr_glimpsebc_comparison}
\small
\setlength{\tabcolsep}{4pt}
\begin{tabular*}{\linewidth}{@{\extracolsep{\fill}}llrrrrrr@{}}
\toprule
Method & Crop & Can & Lift & Square & Tool Hang & Push-T & LIBERO \\
\midrule
Full-frame RNN & Full & 80 & 99 & 70 & 9 &79.01 & 62.8 \\
Full-frame ChiUNet & Full & 98 & 100 & 91 & 33 & 59.0 & 85.2 \\
GliTr teacher & Full & 93 & 99 & 79 & 42 & 77.1 & 78.2 \\
\midrule
GliTr & 32 px & 0 & 2 & 11 & 2 & 11.7 & 27.6 \\
GlimpseBC & 32 px & 99 & 100 & 88 & 62 & 70.63 & 28.8 \\
\addlinespace
GliTr & 48 px & 72 & 3 & 41 & 10 & 24.7 & 42.0 \\
GlimpseBC & 48 px & 96 & 100 & 91 & 38 & 79.31 & 39.2 \\
\addlinespace
GliTr & 64 px & 85 & 6 & 68 & 22 & 48.6 & 55.6 \\
GlimpseBC & 64 px & 98 & 100 & 91 & 44 & 65.88 & 58.6 \\
\bottomrule
\end{tabular*}
  \end{table*}

\begin{table*}[!tp]
\centering
\caption{Fixed center-crop versus GlimpseBC ChiUNet performance and compute
with nine steps (a) and one step (b). Training uses TFLOPs/run and inference
uses GFLOPs/input. RoboMimic is the four-task macro mean and Push-T is normalized
overlap.}
\label{tab:chiunet_compute_summary}
\small
\setlength{\tabcolsep}{4pt}
\textbf{(a) Nine-step compute.}\\[2pt]
\fittable{%
\begin{tabular*}{\linewidth}{@{\extracolsep{\fill}}llrrrrrr@{}}
\toprule
& & \multicolumn{2}{c}{Performance (\%)} &
\multicolumn{2}{c}{Training TFLOPs/run} &
\multicolumn{2}{c}{Inference GFLOPs/input} \\
\cmidrule(lr){3-4}\cmidrule(lr){5-6}\cmidrule(lr){7-8}
Dataset & Crop & Fixed & GlimpseBC & Fixed & GlimpseBC & Fixed & GlimpseBC \\
\midrule
RoboMimic & 32 px & 59.50 & 87.25 & 8{,}697.0 & 9{,}228.6 & 1.687 & 1.707 \\
RoboMimic & 48 px & 72.75 & 81.25 & 17{,}905.1 & 18{,}591.2 & 2.174 & 2.195 \\
RoboMimic & 64 px & 79.00 & 83.25 & 25{,}384.6 & 26{,}287.1 & 2.575 & 2.596 \\
\addlinespace
Push-T & 32 px & 52.29 & 70.63 & 5{,}857.8 & 6{,}128.7 & 1.536 & 1.547 \\
Push-T & 48 px & 62.12 & 79.31 & 10{,}458.8 & 10{,}806.9 & 1.780 & 1.790 \\
Push-T & 64 px & 58.68 & 65.88 & 14{,}196.1 & 14{,}652.3 & 1.980 & 1.991 \\
\bottomrule
\end{tabular*}
}

\vspace{5pt}
\textbf{(b) One-step Push-T performance and inference compute.}\\[2pt]
\begin{tabular*}{\linewidth}{@{\extracolsep{\fill}}lrrrr@{}}
\toprule
Crop & Fixed overlap (\%) & GlimpseBC overlap (\%) & Fixed infer & GlimpseBC infer \\
\midrule
32 px & 47.09 & 69.00 & 0.303 & 0.313 \\
48 px & 64.87 & 71.41 & 0.547 & 0.557 \\
64 px & 60.96 & 68.97 & 0.747 & 0.758 \\
\bottomrule
\end{tabular*}

\end{table*}

\begin{table}[!b]
\centering
\caption{Push-T normalized peak overlap (\%) across policy and sampling-geometry
ablations.}
\label{tab:main_ablation_summary}
\setlength{\tabcolsep}{4.4pt}
\small

\begin{tabular*}{\linewidth}{@{\extracolsep{\fill}}llrrr@{}}
\toprule
Setting & Variant & 32 px & 48 px & 64 px \\
\midrule
RNN regression & Fixed center & 47.55 & 54.09 & 57.83 \\
RNN regression & GlimpseBC & 50.27 & 76.56 & 73.22 \\
\addlinespace
ChiUNet flow matching & Fixed center & 52.29 & 62.12 & 58.68 \\
ChiUNet flow matching & GlimpseBC & 70.63 & 79.31 & 65.88 \\
\midrule
Sampling geometry & Square & 50.27 & 76.56 & 73.22 \\
Sampling geometry & Foveated & 56.18 & 72.81 & 73.91 \\
\bottomrule
\end{tabular*}

\end{table}

On RoboMimic and Push-T, GlimpseBC outperforms GliTr at every shared crop size, with especially large gains on Lift, Square, and Push-T. The largest gap occurs on Lift: the full-frame GliTr teacher reaches 99\% success, and even a fixed 32-pixel center crop reaches 100\%, yet the GliTr student reaches only 2--6\%. We hypothesize that this reflects a mismatch between GliTr's training mechanism and the supervision available in behavioral cloning. GliTr learns its glimpse policy indirectly through a full-frame teacher and auxiliary feature- and prediction-matching objectives. In BC, however, every observation is paired with an expert action, providing a direct, task-aligned signal for whether the selected glimpse contains the information needed for control.

Against the full-frame ChiUNet baseline, GlimpseBC matches performance on Can, Lift, and Square and attains a better performance on Push-T at 48 pixels (79.31 versus 59.0). On LIBERO-Spatial, GlimpseBC is broadly comparable to GliTr, performs substantially worse than the full-frame ChiUNet policy, and remains below the full-frame RNN baseline. We postulate that its clutter and varied object layouts make it easier for a narrow initial glimpse to miss the action-relevant region, which motivates the field-of-view annealing experiments in Section \ref{sec:fov-annealing}.

\subsection{The compute--performance tradeoff}

To quantify the savings in compute of GlimpseBC, we report the FLOPs for each experiment. As the primary change between policies is the visual encoder, these savings are a result of reduced visual input and processing. Table~\ref{tab:chiunet_compute_summary} reports the controlled ChiUNet compute--performance comparison with nine and one flow-matching sampling steps.

For nine-step ChiUNet at a fixed patch width, the fixation predictor adds at most 1.2\% inference and 6.1\% training compute relative to the fixed-crop encoder, and with one sampling step GlimpseBC remains ahead at all three Push-T crop widths. 

A similar saving occurs on RNN based policies. Below are the compute costs of GlimpseBC on the LIBERO-Spatial tasks under this architecture.

\begin{table}[!htbp]
\centering
\caption{LIBERO-Spatial RNN model compute indexed by deployment width. For
annealed runs, these values do not integrate the changing crop size over the
training schedule.}
\label{tab:libero_compute_summary}
\setlength{\tabcolsep}{4pt}
\small
\begin{tabular*}{\linewidth}{@{\extracolsep{\fill}}lrr@{}}
\toprule
\shortstack{Deployment\\view} & \shortstack{Training\\TFLOPs/run} & \shortstack{Inference\\GFLOPs/input} \\
\midrule
Full frame (\(128\times128\)) & 96{,}416.90 & 5.117 \\
32 px & 14{,}719.09 & 0.756 \\
48 px & 24{,}081.75 & 1.244 \\
64 px & 31{,}777.59 & 1.645 \\
96 px & 60{,}208.42 & 3.126 \\
\bottomrule
\end{tabular*}

\end{table}

Unlike the case of Push-T and Robomimic, the computational gains have a more significant performance trade-off. This is reflected in the below table.

\begin{table}[!htbp]
\centering
\caption{Full-frame and fixed-width GlimpseBC RNN success rates (\%) on
LIBERO-Spatial. Fixed-width GlimpseBC uses learned, time-varying fixations and
does not anneal its field of view. Multi-seed evaluations of the full-frame
and 32-pixel RNN settings appear in Appendix~\ref{app:multiseed}; the other
crop widths remain single-seed.}
\label{tab:libero_fixed_matrix}
\footnotesize
\setlength{\tabcolsep}{2pt}
\begin{tabular*}{\linewidth}{@{\extracolsep{\fill}}lrrrrr@{}}
\toprule
Task & \shortstack{Full\\frame} & \shortstack{GlimpseBC\\32} & \shortstack{GlimpseBC\\48} & \shortstack{GlimpseBC\\64} & \shortstack{GlimpseBC\\96} \\
\midrule
0 & 62 & 46 & 88 & 84 & 82 \\
1 & 28 & 0 & 66 & 56 & 74 \\
2 & 82 & 50 & 12 & 72 & 82 \\
3 & 78 & 40 & 54 & 84 & 80 \\
4 & 70 & 2 & 18 & 30 & 44 \\
5 & 90 & 66 & 10 & 84 & 60 \\
6 & 74 & 0 & 32 & 76 & 70 \\
7 & 64 & 0 & 38 & 26 & 0 \\
8 & 44 & 72 & 74 & 68 & 90 \\
9 & 36 & 12 & 0 & 6 & 14 \\
\midrule
Macro mean & 62.8 & 28.8 & 39.2 & 58.6 & 59.6 \\
\bottomrule
\end{tabular*}
\end{table}

Beyond characterizing the compute–performance tradeoff, these results provide a clear diagnosis of why narrow visual budgets are difficult to learn. Early in training, an inaccurate fixation can exclude the task-relevant region, leaving the action loss with little guidance about where the crop should move. The policy can become trapped with uninformative visual inputs before learning a useful fixation strategy. This is why we introduce field-of-view annealing in Section~\ref{sec:fov-annealing}, which provides broader context early in training and gradually shrinks the view after the model has begun to localize relevant regions.

\subsection{Architectural and geometric ablations}

On Push-T, we test whether learned fixation depends on the downstream policy
(RNN regression or ChiUNet flow matching), sampling geometry, or crop width.
Complete results and compute appear below and in Appendix~\ref{app:controlled-ablations}.
For geometry, the square variant is our standard square crop. The foveated variant is a circular view with a sharp center (40\% of the outer radius) and a
Gaussian-blurred periphery (\(\sigma=2\) output pixels).

\subsubsection{Downstream action-policy architecture}

Table~\ref{tab:architecture_ablation} repeats the fixed-center versus GlimpseBC
comparison under both downstream policy families for the shared Push-T crop
widths. Each center/GlimpseBC pair uses the same downstream policy and
evaluation protocol.

\begin{table}[!htbp]
\centering
\caption{Push-T normalized peak overlap (\%) across downstream action-policy
architectures. Comparisons are controlled within, but not across, each
architecture family. ChiUNet entries use nine sampling steps.}
\label{tab:architecture_ablation}
\setlength{\tabcolsep}{4pt}
\footnotesize
\begin{tabular*}{\linewidth}{@{\extracolsep{\fill}}rcc@{\qquad}cc@{}}
\toprule
& \multicolumn{2}{c}{RNN regression} &
\multicolumn{2}{c}{ChiUNet flow matching} \\
\cmidrule(lr){2-3}\cmidrule(lr){4-5}
Crop (px) & Fixed center & GlimpseBC & Fixed center & GlimpseBC \\
\midrule
32 & 47.55 & 50.27 & 52.29 & 70.63 \\
48 & 54.09 & 76.56 & 62.12 & 79.31 \\
64 & 57.83 & 73.22 & 58.68 & 65.88 \\
\bottomrule
\end{tabular*}

\end{table}

In particular, the above table demonstrates that GlimpseBC can outperform a fixed center crop across different downstream policy architectures, and is thus a modular visual encoder that is not tied to a specific policy design (or loss function).

\subsubsection{Sampling geometry}

We also vary the geometry of the learned glimpse while keeping the RNN policy,
training objective, output width, and evaluation protocol fixed. The uniform
variant extracts the square crop used by GlimpseBC. The foveated variant instead
uses a finite circular local view with a sharp center and a Gaussian-blurred
periphery. 

\begin{table}[!htbp]
\centering
\caption{Push-T sampling-geometry ablation for fixed-width GlimpseBC with the RNN regression policy. Overlap values are normalized peak overlap percentages. No field-of-view annealing is used.}
\label{tab:geometry_ablation}
\setlength{\tabcolsep}{5.4pt}
\small
\setlength{\abovecaptionskip}{8pt}
\begin{minipage}[t]{\linewidth}
\vspace{0pt}
\centering
\textbf{(a) Rollout performance.}\\[2pt]
\begin{tabular*}{\linewidth}{@{\extracolsep{\fill}}rrr@{}}
\toprule
Crop (px) & Uniform & Foveated \\
\midrule
24 & 45.72 & 47.86 \\
32 & 50.27 & 56.18 \\
48 & 76.56 & 72.81 \\
64 & 73.22 & 73.91 \\
\bottomrule
\end{tabular*}
\end{minipage}\par\medskip
\begin{minipage}[t]{\linewidth}
\vspace{0pt}
\centering
\textbf{(b) Reported model compute (uniform / foveated).}\\[2pt]
\begin{tabular*}{\linewidth}{@{\extracolsep{\fill}}rrr@{}}
\toprule
Crop (px) & Inference GFLOPs/input & Training TFLOPs/run \\
\midrule
24 & 0.757 / 0.757 & 14{,}653.1 / 14{,}658.2 \\
32 & 0.792 / 0.793 & 15{,}332.7 / 15{,}340.8 \\
48 & 1.036 / 1.037 & 20{,}011.0 / 20{,}027.3 \\
64 & 1.236 / 1.239 & 23{,}856.4 / 23{,}884.2 \\
\bottomrule
\end{tabular*}
\end{minipage}
\par

\end{table}

Our results (Table \ref{tab:geometry_ablation}) show that GlimpseBC performs well under both uniform and foveated views. Thus, the idea of using a softly differentiable glimpse generalizes beyond the square crop utilized in this paper.

\section{Field-of-view annealing}
\label{sec:fov-annealing}

Field-of-view annealing targets the LIBERO-Spatial failure mode in Section~\ref{sec:experiments}, where a narrow initial crop can miss the relevant objects. We evaluate the geometric schedule from Section~\ref{sec:method} on Push-T and LIBERO-Spatial with the RNN policy. All schedules shrink from \(S_0\) to the deployment width \(S_T\) for 100{,}000 updates. Rollout comparisons hold \(S_T\) fixed.

\subsection{Schedule selection}

\begin{table}[!t]
\centering
\caption{Held-out action N-MSE used to select \(S_0\) for each task and target
\(S_T\). Bold marks the selected candidate. Dashes mark start widths \(S_0 \le S_T\), which are not valid
annealing schedules.}
\label{tab:annealing_selection}
\footnotesize
\setlength{\tabcolsep}{3pt}
\begin{minipage}[t]{\linewidth}
\vspace{0pt}
\centering
\textbf{(a) Push-T.}\\[2pt]
\begin{tabular*}{\linewidth}{@{\extracolsep{\fill}}lrrrr@{}}
\toprule
\(S_T\) & \(S_0=48\) & \(S_0=72\) & \(S_0=96\) & Selected \\
\midrule
24 & 0.025726 & \textbf{0.023068} & 0.024223 & 72 \\
32 & 0.023999 & 0.022810 & \textbf{0.021688} & 96 \\
48 & -- & 0.022612 & \textbf{0.021090} & 96 \\
64 & -- & 0.023463 & \textbf{0.021434} & 96 \\
\bottomrule
\end{tabular*}
\end{minipage}\par\medskip
\begin{minipage}[t]{\linewidth}
\vspace{0pt}
\centering
\textbf{(b) LIBERO-Spatial tasks 1--3.}\\[2pt]
\setlength{\tabcolsep}{3pt}
\begin{tabular*}{\linewidth}{@{\extracolsep{\fill}}llrrrr@{}}
\toprule
Task & Target \(S_T\) & \(S_0=64\) & \(S_0=96\) & \(S_0=128\) & Selected \(S_0\) \\
\midrule
1 & 32 & 0.077804 & \textbf{0.073074} & 0.079789 & 96 \\
1 & 48 & \textbf{0.073814} & 0.079631 & 0.077997 & 64 \\
1 & 64 & -- & 0.077329 & \textbf{0.071642} & 128 \\
1 & 96 & -- & -- & \textbf{0.083373} & 128 (only) \\
\addlinespace
2 & 32 & 0.070098 & \textbf{0.066109} & 0.066229 & 96 \\
2 & 48 & 0.071335 & \textbf{0.070074} & 0.071409 & 96 \\
2 & 64 & -- & \textbf{0.073061} & 0.074320 & 96 \\
2 & 96 & -- & -- & \textbf{0.068073} & 128 (only) \\
\addlinespace
3 & 32 & \textbf{0.066799} & 0.073521 & 0.078366 & 64 \\
3 & 48 & 0.076817 & 0.076148 & \textbf{0.075652} & 128 \\
3 & 64 & -- & 0.068394 & \textbf{0.067723} & 128 \\
3 & 96 & -- & -- & \textbf{0.069993} & 128 (only) \\
\bottomrule
\end{tabular*}
\end{minipage}
\par

\end{table}

For each task and deployment width, we select the candidate \(S_0\) with the
lowest held-out normalized action mean-squared error (N-MSE). We use an 80/20
split of demonstration rollouts for training and validation. Only the selected schedule is then evaluated with
environment rollouts.

Searching over initial widths requires training a separate policy for every
task, target width, and candidate start width, so we restrict the
LIBERO-Spatial search to tasks 1--3. Table~\ref{tab:annealing_selection}
reports the N-MSE values used for selection and the remaining validation metrics
appear in Appendix~\ref{app:annealing-validation}.

\begingroup

\endgroup

\subsection{Rollout evaluation}

Table~\ref{tab:annealing_rollouts} compares each selected or sole evaluated
schedule with a model trained directly at the same target crop width.

\begin{table}[!t]
\centering
\caption{Rollouts for validation-selected or sole schedules. Push-T
reports normalized peak overlap (\%), LIBERO-Spatial reports success (\%), and
\(\Delta\) is in percentage points. Additional multi-seed annealing
experiments appear in Appendix~\ref{app:multiseed}, with the distinct
schedules specified there.}
\label{tab:annealing_rollouts}
\footnotesize
\setlength{\tabcolsep}{3pt}
\setlength{\abovecaptionskip}{8pt}
\begin{minipage}[t]{\linewidth}
\vspace{0pt}
\centering
\textbf{(a) Push-T.}\\[2pt]
\begin{tabular*}{\linewidth}{@{\extracolsep{\fill}}lrrr@{}}
\toprule
\(S_0 \rightarrow S_T\) (px) & No annealing & Annealed & \(\Delta\) \\
\midrule
\(72 \rightarrow 24\) & 45.72 & 57.59 & \(+11.87\) \\
\(96 \rightarrow 32\) & 50.27 & 62.59 & \(+12.32\) \\
\(96 \rightarrow 48\) & 76.56 & 78.53 & \(+1.97\) \\
\(96 \rightarrow 64\) & 73.22 & 74.56 & \(+1.34\) \\
\bottomrule
\end{tabular*}
\end{minipage}\par\medskip
\begin{minipage}[t]{\linewidth}
\vspace{0pt}
\centering
\textbf{(b) LIBERO-Spatial tasks 1--3.}\\[2pt]
\begin{tabular*}{\linewidth}{@{\extracolsep{\fill}}ccccc@{}}
\toprule
Task & \(S_0 \rightarrow S_T\) (px) & No annealing & Annealed & \(\Delta\) \\
\midrule
1 & \(96 \rightarrow 32\)  & 0 & 24 & \(+24\) \\
1 & \(64 \rightarrow 48\)  & 66 & 66 & \(\phantom{+}0\) \\
1 & \(128 \rightarrow 64\) & 56 & 74 & \(+18\) \\
1 & \(128 \rightarrow 96\) & 74 & 72 & \(-2\) \\
\midrule
2 & \(96 \rightarrow 32\)  & 50 & 0 & \(-50\) \\
2 & \(96 \rightarrow 48\)  & 12 & 48 & \(+36\) \\
2 & \(96 \rightarrow 64\)  & 72 & 96 & \(+24\) \\
2 & \(128 \rightarrow 96\) & 82 & 96 & \(+14\) \\
\midrule
3 & \(64 \rightarrow 32\)  & 40 & 68 & \(+28\) \\
3 & \(128 \rightarrow 48\) & 54 & 72 & \(+18\) \\
3 & \(128 \rightarrow 64\) & 84 & 54 & \(-30\) \\
3 & \(128 \rightarrow 96\) & 80 & 74 & \(-6\) \\
\bottomrule
\end{tabular*}
\end{minipage}
\par

\end{table}

On Push-T, the selected schedule improves over fixed-crop training at all four
target widths, with the largest gains at 24 and 32 pixels. Appendix~\ref{app:pusht-annealing}
reports the corresponding compute. On LIBERO-Spatial, annealing raises mean success across the twelve task--width settings from 55.8\% to 62.0\%, improving
seven, matching one, and regressing four. The largest gains occur where
fixed-width training nearly fails (task 1 at 32 pixels, 0 to 24; task 2 at 48 pixels, 12 to 48), consistent with annealing preventing a narrow initial glimpse
from missing the objects, whereas all four regressions occur where fixed-width
training already reaches at least 50\%. 

This is consistent with the intended role of field-of-view annealing: it is most useful when a narrow initial view makes fixation learning difficult. More generally, the field-of-view schedule is a training hyperparameter of GlimpseBC, with fixed-width training corresponding to the trivial schedule in which the field of view begins at the deployment width. Nontrivial annealing is therefore not expected to improve every setting, but rather to provide a mechanism for recovering useful fixation gradients when the target view is too narrow to optimize directly.

\FloatBarrier
\section{Conclusion}

We introduced GlimpseBC, which learns where to look and what to do from global-view demonstrations, choosing each crop at inference only from previous glimpses. Through experiments, it matches or outperforms the fixed-center policy in all 15 comparisons and outperforms GliTr at every shared crop size on RoboMimic and Push-T, showing that expert actions alone can train an effective glimpse policy. In addition, field-of-view annealing can improve narrow glimpses without changing the deployment-time crop size. 

Although our method performs well on object manipulation tasks, it struggles with more complex tasks and cluttered environments. Future work could extend saccadic behavioral cloning to more challenging settings, such as humanoid control, and explore its deployment on physical robots.

\section*{LLM Usage Statement}
OpenAI's ChatGPT Astra and Anthropic's Claude Opus 5.5 assisted with code implementation and running experiments. Codex was also utilized to assist with LaTeX formatting, table layout, and proofreading/polishing content. The authors assume responsibility for all content.

{
  \small
  \bibliographystyle{ieeenat_fullname}
  \bibliography{references}
}

\clearpage
\appendix
\setcounter{page}{1}
\onecolumn
\begingroup
\renewcommand{\twocolumn}[1][]{#1\par}

\maketitlesupplementary

\endgroup
\begingroup
\setlength{\intextsep}{6pt}
\section{Ablations}
\label{app:controlled-ablations}

Throughout this appendix, \emph{fixed center} denotes a crop whose location never moves, whereas \emph{fixed width} denotes GlimpseBC with learned, time-varying
fixations but no field-of-view annealing. Annealed GlimpseBC also learns its
fixations, but its source width shrinks during training.

\subsection{Visual budget} \label{app:compute}

\subsubsection{Baselines}

We now report the performance across different crops. For baselines, we have the following full frame runs.

\begin{table}[H]
\centering
\caption{Full-frame RNN baselines. RoboMimic and LIBERO report success rates
(\%), while Push-T reports normalized overlap as a percentage.}
\label{tab:appendix_full_frame_baselines}
\small
\begin{tabular*}{\linewidth}{@{\extracolsep{\fill}}lclclclc@{}}
\toprule
\multicolumn{2}{c}{\rule[-0.8ex]{0pt}{3.2ex}\textbf{RoboMimic}} &
\multicolumn{2}{c}{\textbf{Push-T}} &
\multicolumn{4}{c}{\textbf{LIBERO-Spatial}} \\
\cmidrule(lr){1-2}\cmidrule(lr){3-4}\cmidrule(lr){5-8}
Task & Success (\%) & Task & Overlap &
Task & Success (\%) & Task & Success (\%) \\
\midrule
Can       & 80 & Push-T & 79.01 & 0 & 62 & 5 & 90 \\
Lift      & 99 &        &       & 1 & 28 & 6 & 74 \\
Square    & 70 &        &       & 2 & 82 & 7 & 64 \\
Tool Hang & 9  &        &       & 3 & 78 & 8 & 44 \\
          &    &        &       & 4 & 70 & 9 & 36 \\
\bottomrule
\end{tabular*}

\end{table}

In addition, we report the fixed center crop baselines and their compute. This serves as a baseline for the compute and performance for a given crop without the active vision mechanism of GlimpseBC.

\begin{table}[H]
\centering
\caption{Fixed center-crop RNN performance and compute. Training compute is
TFLOPs per run; inference compute is GFLOPs per policy input.}
\label{tab:appendix_center_crop_rnn_compute}
\setlength{\tabcolsep}{4pt}
\small
\begin{tabular*}{\linewidth}{@{\extracolsep{\fill}}llrrr@{}}
\toprule
Task & Crop (px) & Performance (\%) & Training TFLOPs & Inference GFLOPs \\
\midrule
Can       & 32 & 48.00 & 12{,}981.5 & 0.675 \\
Can       & 48 & 72.00 & 22{,}189.6 & 1.162 \\
Can       & 64 & 82.00 & 29{,}669.1 & 1.563 \\
Lift      & 32 & 100.00 & 17{,}305.8 & 0.900 \\
Lift      & 48 & 100.00 & 26{,}513.9 & 1.388 \\
Lift      & 64 & 99.00 & 33{,}993.4 & 1.788 \\
Square    & 32 & 16.00 & 12{,}981.5 & 0.675 \\
Square    & 48 & 52.00 & 22{,}189.6 & 1.162 \\
Square    & 64 & 79.00 & 29{,}669.1 & 1.563 \\
Tool Hang & 32 & 19.00 & 12{,}981.5 & 0.675 \\
Tool Hang & 48 & 12.00 & 22{,}189.6 & 1.162 \\
Tool Hang & 64 & 8.00 & 29{,}669.1 & 1.563 \\
Push-T    & 32 & 47.55 & 14{,}442.0 & 0.750 \\
Push-T    & 48 & 54.09 & 19{,}043.1 & 0.994 \\
Push-T    & 64 & 57.83 & 22{,}780.4 & 1.194 \\
\bottomrule
\end{tabular*}

\end{table}

\subsubsection{Complete ChiUNet results}
\label{app:chiunet}

The results in the previous subsubsection arose from the RNN architecture. We now report the analogous results with flow matching and the ChiUNet architecture. 

\begin{table}[H]
\centering
\caption{Full-frame ChiUNet evaluation results. Training FLOPs are reported
in PFLOPs, while evaluation FLOPs are reported in TFLOPs. Evaluation FLOPs
include all evaluated NFE settings.}
\label{tab:full-frame-chiunet-results}
\footnotesize
\fittable{%
\begin{tabular*}{\linewidth}{@{\extracolsep{\fill}}llccccc@{}}
\toprule
& &
\multicolumn{3}{c}{Success Rate} &
\multicolumn{2}{c}{Compute} \\
\cmidrule(lr){3-5}
\cmidrule(lr){6-7}
Benchmark &
Task &
NFE 1 &
NFE 3 &
NFE 9 &
Train PFLOPs &
Eval TFLOPs \\
\midrule
RoboMimic
& Can
& 0.970 & 1.000 & 0.980
& 47.766 & 45.587 \\
RoboMimic
& Lift
& 1.000 & 1.000 & 1.000
& 47.766 & 45.587 \\
RoboMimic
& Square
& 0.900 & 0.860 & 0.910
& 47.766 & 45.587 \\
RoboMimic
& Tool Hang
& 0.110 & 0.120 & 0.330
& 47.766 & 45.587 \\
\midrule
Push-T
& Push-T
& 0.609 & 0.622 & 0.590
& 28.093 & 22.816 \\
\midrule
LIBERO-Spatial
& Task 0
& 0.820 & 0.720 & 0.720
& 92.134 & 14.752 \\
LIBERO-Spatial
& Task 1
& 0.680 & 0.860 & 0.740
& 92.134 & 17.107 \\
LIBERO-Spatial
& Task 2
& 1.000 & 0.940 & 0.980
& 92.134 & 11.600 \\
LIBERO-Spatial
& Task 3
& 0.780 & 0.920 & 0.920
& 92.134 & 12.853 \\
LIBERO-Spatial
& Task 4
& 0.940 & 0.980 & 0.940
& 92.134 & 15.121 \\
LIBERO-Spatial
& Task 5
& 0.680 & 0.920 & 0.880
& 92.134 & 14.716 \\
LIBERO-Spatial
& Task 6
& 0.820 & 0.860 & 0.880
& 92.134 & 14.746 \\
LIBERO-Spatial
& Task 7
& 0.840 & 0.980 & 0.980
& 92.134 & 15.648 \\
LIBERO-Spatial
& Task 8
& 0.740 & 0.780 & 0.720
& 92.134 & 17.895 \\
LIBERO-Spatial
& Task 9
& 0.660 & 0.820 & 0.760
& 92.134 & 18.464 \\
\bottomrule
\end{tabular*}%
}

\end{table}

\begin{table}[H]
\centering
\caption{Fixed center-crop results using the standard image encoder, a
ChiUNet policy, and the flow-matching objective. Success and inference-compute
entries are reported in the order 9/3/1 sampling steps.}
\label{tab:center_crop_chiunet_results}
\footnotesize
\fittable{
\begin{tabular*}{\linewidth}{@{\extracolsep{\fill}}lrccc@{}}
\toprule
Task & Crop (px) & Success or overlap (\%; 9/3/1) &
Training (TFLOPs) & Inference (GFLOPs/input; 9/3/1) \\
\midrule
Can       & 32 & 67 / 65 / 63 & 8{,}697.0  & 1.687 / 0.761 / 0.452 \\
Can       & 48 & 82 / 87 / 82 & 17{,}905.1 & 2.174 / 1.248 / 0.939 \\
Can       & 64 & 96 / 97 / 92 & 25{,}384.6 & 2.575 / 1.649 / 1.340 \\
Lift      & 32 & 100 / 100 / 100 & 8{,}697.0 & 1.687 / 0.761 / 0.452 \\
Lift      & 48 & 100 / 100 / 100 & 17{,}905.1 & 2.174 / 1.248 / 0.939 \\
Lift      & 64 & 100 / 100 / 100 & 25{,}384.6 & 2.575 / 1.649 / 1.340 \\
Square    & 32 & 31 / 27 / 19 & 8{,}697.0 & 1.687 / 0.761 / 0.452 \\
Square    & 48 & 73 / 72 / 72 & 17{,}905.1 & 2.174 / 1.248 / 0.939 \\
Square    & 64 & 88 / 85 / 80 & 25{,}384.6 & 2.575 / 1.649 / 1.340 \\
Tool Hang & 32 & 40 / 16 / 19 & 8{,}697.0 & 1.687 / 0.761 / 0.452 \\
Tool Hang & 48 & 36 / 3 / 19 & 17{,}905.1 & 2.174 / 1.248 / 0.939 \\
Tool Hang & 64 & 32 / 10 / 12 & 25{,}384.6 & 2.575 / 1.649 / 1.340 \\
Push-T    & 32 & 52.29 / 48.16 / 47.09 & 5{,}857.8 & 1.536 / 0.611 / 0.303 \\
Push-T    & 48 & 62.12 / 63.00 / 64.87 & 10{,}458.8 & 1.780 / 0.855 / 0.547 \\
Push-T    & 64 & 58.68 / 59.12 / 60.96 & 14{,}196.1 & 1.980 / 1.055 / 0.747 \\
\bottomrule
\end{tabular*}
}

\end{table}

\begin{table}[H]
\centering
\caption{Learned-fixation results using the standard GlimpseBC image encoder,
a ChiUNet policy, and the flow-matching objective. Success and
inference-compute entries are reported in the order 9/3/1 sampling steps.}
\label{tab:learned_fixation_chiunet_results}
\footnotesize
\fittable{
\begin{tabular*}{\linewidth}{@{\extracolsep{\fill}}lrccc@{}}
\toprule
Task & Patch (px) & Success or overlap (\%; 9/3/1) &
Training (TFLOPs) & Inference (GFLOPs/input; 9/3/1) \\
\midrule
Can       & 32 & 99 / 99 / 98 & 9{,}228.6  & 1.707 / 0.781 / 0.472 \\
Can       & 48 & 96 / 95 / 95 & 18{,}591.2 & 2.195 / 1.269 / 0.960 \\
Can       & 64 & 98 / 99 / 99 & 26{,}287.1 & 2.596 / 1.669 / 1.361 \\
Lift      & 32 & 100 / 100 / 100 & 9{,}228.6 & 1.707 / 0.781 / 0.472 \\
Lift      & 48 & 100 / 100 / 100 & 18{,}591.2 & 2.195 / 1.269 / 0.960 \\
Lift      & 64 & 100 / 100 / 100 & 26{,}287.1 & 2.596 / 1.669 / 1.361 \\
Square    & 32 & 88 / 86 / 90 & 9{,}228.6 & 1.707 / 0.781 / 0.472 \\
Square    & 48 & 91 / 86 / 77 & 18{,}591.2 & 2.195 / 1.269 / 0.960 \\
Square    & 64 & 91 / 87 / 80 & 26{,}287.1 & 2.596 / 1.669 / 1.361 \\
Tool Hang & 32 & 62 / 12 / 14 & 9{,}228.6 & 1.707 / 0.781 / 0.472 \\
Tool Hang & 48 & 38 / 10 / 12 & 18{,}591.2 & 2.195 / 1.269 / 0.960 \\
Tool Hang & 64 & 44 / 6 / 34 & 26{,}287.1 & 2.596 / 1.669 / 1.361 \\
Push-T    & 32 & 70.63 / 68.66 / 69.00 & 6{,}128.7 & 1.547 / 0.622 / 0.313 \\
Push-T    & 48 & 79.31 / 70.92 / 71.41 & 10{,}806.9 & 1.790 / 0.866 / 0.557 \\
Push-T    & 64 & 65.88 / 60.31 / 68.97 & 14{,}652.3 & 1.991 / 1.066 / 0.758 \\
\bottomrule
\end{tabular*}
}

\end{table}

\endgroup
\clearpage
\twocolumn
\section{Field of view annealing}
\subsection{Offline validation for annealing schedules}
\label{app:annealing-validation}

The main paper reports the action N-MSE used to select each initial crop
width \(S_0\). Tables~\ref{tab:pusht-annealed-validation}--\ref{tab:libero-annealed-validation}
give all recorded validation metrics. The full-chunk metrics average error over
the entire predicted action sequence, while the executed-prefix metrics use
only the actions the policy executes before replanning. Both are computed in
the normalized action space used for policy training. In each group, bold marks
the \(S_0\) with the lowest full-chunk N-MSE, which is the selection criterion.
RoboMimic has only one initial width for each endpoint and therefore does not
provide a schedule-selection comparison.

\begin{table}[!htbp]
\centering
\caption{Push-T offline validation for annealed GlimpseBC. Bold marks the
selected initial width \(S_0\) for each deployment width \(S_T\).}
\label{tab:pusht-annealed-validation}
\setlength{\tabcolsep}{5pt}
\footnotesize

\begin{tabular*}{\linewidth}{@{\extracolsep{\fill}}rrrrrr@{}}
\toprule
& & \multicolumn{2}{c}{Full chunk} & \multicolumn{2}{c}{Executed prefix} \\
\cmidrule(lr){3-4}\cmidrule(lr){5-6}
\(S_T\) & \(S_0\) & N-MSE & N-MAE & N-MSE & N-MAE \\
\midrule
24 & 48 & 0.025726 & 0.096664 & 0.012876 & 0.069852 \\
   & \textbf{72} & \textbf{0.023068} & 0.090473 & 0.011708 & 0.066095 \\
   & 96 & 0.024223 & 0.092157 & 0.012147 & 0.067143 \\
\addlinespace
32 & 48 & 0.023999 & 0.094776 & 0.012361 & 0.069459 \\
   & 72 & 0.022810 & 0.090559 & 0.012285 & 0.067114 \\
   & \textbf{96} & \textbf{0.021688} & 0.088753 & 0.011579 & 0.065998 \\
\addlinespace
48 & 72 & 0.022612 & 0.092080 & 0.012170 & 0.068621 \\
   & \textbf{96} & \textbf{0.021090} & 0.089215 & 0.011541 & 0.066987 \\
\addlinespace
64 & 72 & 0.023463 & 0.095122 & 0.012779 & 0.070879 \\
   & \textbf{96} & \textbf{0.021434} & 0.090141 & 0.011601 & 0.067261 \\
\bottomrule
\end{tabular*}

\end{table}

\begin{table}[!htbp]
\centering
\caption{RoboMimic offline validation for annealed GlimpseBC. Every run starts
at \(S_0=84\) pixels, so each row is the only schedule for its task and
deployment width \(S_T\).}
\label{tab:robomimic-annealed-validation}
\setlength{\tabcolsep}{5pt}
\footnotesize

\begin{tabular*}{\linewidth}{@{\extracolsep{\fill}}lrrrrr@{}}
\toprule
& & \multicolumn{2}{c}{Full chunk} & \multicolumn{2}{c}{Executed prefix} \\
\cmidrule(lr){3-4}\cmidrule(lr){5-6}
Task & \(S_T\) & N-MSE & N-MAE & N-MSE & N-MAE \\
\midrule
Can & 32 & 0.024887 & 0.065051 & 0.025561 & 0.065499 \\
    & 48 & 0.024821 & 0.063659 & 0.025038 & 0.064002 \\
    & 64 & 0.025839 & 0.066260 & 0.025862 & 0.066431 \\
\addlinespace
Lift & 32 & 0.048528 & 0.114139 & 0.038761 & 0.098115 \\
     & 48 & 0.050567 & 0.116512 & 0.040541 & 0.100816 \\
     & 64 & 0.052244 & 0.117231 & 0.042567 & 0.101862 \\
\addlinespace
Square & 32 & 0.035815 & 0.080039 & 0.035492 & 0.080099 \\
       & 48 & 0.033151 & 0.078847 & 0.032915 & 0.078822 \\
       & 64 & 0.033490 & 0.079008 & 0.033177 & 0.078905 \\
\addlinespace
Tool Hang & 32 & 0.021217 & 0.047045 & 0.021310 & 0.046584 \\
          & 48 & 0.020472 & 0.044413 & 0.020390 & 0.043954 \\
          & 64 & 0.021704 & 0.047164 & 0.021798 & 0.046542 \\
\bottomrule
\end{tabular*}

\end{table}

\begin{table}[!htbp]
\centering
\caption{LIBERO-Spatial (tasks 1--3) offline validation for annealed GlimpseBC.
Selection is performed independently for each task and deployment width
\(S_T\); bold marks the selected \(S_0\). \(^\dagger\)Sole candidate; no
selection was made.}
\label{tab:libero-annealed-validation}
\renewcommand{\arraystretch}{0.94}
\setlength{\tabcolsep}{5pt}
\footnotesize

\begin{tabular*}{\linewidth}{@{\extracolsep{\fill}}crrrrrr@{}}
\toprule
& & & \multicolumn{2}{c}{Full chunk} & \multicolumn{2}{c}{Executed prefix} \\
\cmidrule(lr){4-5}\cmidrule(lr){6-7}
Task & \(S_T\) & \(S_0\) & N-MSE & N-MAE & N-MSE & N-MAE \\
\midrule
1 & 32 & 64 & 0.077804 & 0.152160 & 0.078626 & 0.152567 \\
  &    & \textbf{96} & \textbf{0.073074} & 0.151650 & 0.074079 & 0.152216 \\
  &    & 128 & 0.079789 & 0.156261 & 0.081040 & 0.156949 \\
\addlinespace
  & 48 & \textbf{64} & \textbf{0.073814} & 0.148486 & 0.074772 & 0.149052 \\
  &    & 96 & 0.079631 & 0.155588 & 0.081251 & 0.156682 \\
  &    & 128 & 0.077997 & 0.153858 & 0.079472 & 0.154706 \\
\addlinespace
  & 64 & 96 & 0.077329 & 0.154187 & 0.078554 & 0.155066 \\
  &    & \textbf{128} & \textbf{0.071642} & 0.146305 & 0.073362 & 0.147158 \\
\addlinespace
  & 96 & 128\(^\dagger\) & 0.083373 & 0.156885 & 0.085010 & 0.157822 \\
\midrule
2 & 32 & 64 & 0.070098 & 0.145359 & 0.071866 & 0.146429 \\
  &    & \textbf{96} & \textbf{0.066109} & 0.143359 & 0.066755 & 0.143862 \\
  &    & 128 & 0.066229 & 0.140709 & 0.067304 & 0.141225 \\
\addlinespace
  & 48 & 64 & 0.071335 & 0.145299 & 0.072455 & 0.145550 \\
  &    & \textbf{96} & \textbf{0.070074} & 0.147963 & 0.071399 & 0.148961 \\
  &    & 128 & 0.071409 & 0.147244 & 0.071927 & 0.147531 \\
\addlinespace
  & 64 & \textbf{96} & \textbf{0.073061} & 0.147580 & 0.074225 & 0.148310 \\
  &    & 128 & 0.074320 & 0.149002 & 0.074505 & 0.148995 \\
\addlinespace
  & 96 & 128\(^\dagger\) & 0.068073 & 0.143618 & 0.069113 & 0.144193 \\
\midrule
3 & 32 & \textbf{64} & \textbf{0.066799} & 0.146901 & 0.067318 & 0.146862 \\
  &    & 96 & 0.073521 & 0.147611 & 0.075215 & 0.148398 \\
  &    & 128 & 0.078366 & 0.152982 & 0.080546 & 0.153992 \\
\addlinespace
  & 48 & 64 & 0.076817 & 0.153484 & 0.079131 & 0.154802 \\
  &    & 96 & 0.076148 & 0.147904 & 0.078072 & 0.148565 \\
  &    & \textbf{128} & \textbf{0.075652} & 0.150184 & 0.077499 & 0.150995 \\
\addlinespace
  & 64 & 96 & 0.068394 & 0.143532 & 0.070177 & 0.144610 \\
  &    & \textbf{128} & \textbf{0.067723} & 0.142342 & 0.069789 & 0.143598 \\
\addlinespace
  & 96 & 128\(^\dagger\) & 0.069993 & 0.143636 & 0.071658 & 0.144229 \\
\bottomrule
\end{tabular*}

\end{table}

\begin{table*}[!tp]
\subsection{Selected Push-T annealing results}
\label{app:pusht-annealing}
\centering
\caption{Selected Push-T annealing results. Training seed 0 and evaluation
seed 10{,}000. Overlap is normalized Push-T score. The reported compute is
indexed by deployment width and should not be interpreted as
schedule-integrated training cost for the annealed runs.}
\label{tab:pusht_matched_results}
\small
\setlength{\tabcolsep}{3pt}
\begin{tabular*}{\linewidth}{@{\extracolsep{\fill}}llrrr@{}}
\toprule
Model & View (px) & Overlap & Infer GF/input & Reported train TF \\
\midrule
Baseline & \(84\times84\) crop & 0.7901 & 1.787 & 33963.6 \\
\midrule
GlimpseBC, fixed width & 24 & 0.4572 & 0.757 & 14653.1 \\
GlimpseBC, fixed width & 32 & 0.5027 & 0.792 & 15332.7 \\
GlimpseBC, fixed width & 48 & 0.7656 & 1.036 & 20011.0 \\
GlimpseBC, fixed width & 64 & 0.7322 & 1.236 & 23856.4 \\
\midrule
GlimpseBC, annealed & \(72\rightarrow24\) & 0.5759 & 0.757 & 14653.1 \\
GlimpseBC, annealed & \(96\rightarrow32\) & 0.6259 & 0.792 & 15332.7 \\
GlimpseBC, annealed & \(96\rightarrow48\) & 0.7853 & 1.036 & 20011.0 \\
GlimpseBC, annealed & \(96\rightarrow64\) & 0.7456 & 1.236 & 23856.4 \\
\bottomrule
\end{tabular*}

\end{table*}

\FloatBarrier

\section{GliTr results}
\label{app:glitr}

\begin{table}[!htbp]
\centering
\caption{GliTr performance on the RoboMimic tasks. Values report final task
success rate (\%). The teachers observe the full \(84\times84\) image, while
the \(p2\), \(p3\), and \(p4\) students use \(32\times32\),
\(48\times48\), and \(64\times64\) inputs, respectively.}
\label{tab:glitr-robomimic}
\setlength{\tabcolsep}{5pt}
\small
\begin{tabular*}{\linewidth}{@{\extracolsep{\fill}}lcccc@{}}
\toprule
Task & Teacher & Student \(p2\) & Student \(p3\) & Student \(p4\) \\
     & \(84\times84\) & \(32\times32\) & \(48\times48\) & \(64\times64\) \\
\midrule
Can       & 93.0 & 0.0  & 72.0 & 85.0 \\
Lift      & 99.0 & 2.0  & 3.0  & 6.0 \\
Square    & 79.0 & 11.0 & 41.0 & 68.0 \\
Tool Hang & 42.0 & 2.0 & 10.0 & 22.0 \\
\bottomrule
\end{tabular*}

\end{table}

\begin{table}[!htbp]
\centering
\caption{GliTr results on Push-T. The teacher observes the full frame;
students use crops of 32, 48, or 64 pixels. Performance is normalized overlap
at training step 199999, expressed as a percentage.}
\label{tab:glitr-pusht}
\setlength{\tabcolsep}{5pt}
\small
\begin{tabular*}{\linewidth}{@{\extracolsep{\fill}}lcccc@{}}
\toprule
Task & Teacher & \shortstack{Student\\(32 px)} & \shortstack{Student\\(48 px)} & \shortstack{Student\\(64 px)} \\
\midrule
Push-T & 77.1\% & 11.7\% & 24.7\% & 48.6\% \\
\bottomrule
\end{tabular*}

\end{table}

\begin{table}[!htbp]
\centering
\caption{GliTr results on the ten LIBERO-Spatial tasks. The teacher observes
the full frame; students use crops of 32, 48, or 64 pixels. Values are episode
success rates at training step 199999.}
\label{tab:glitr-libero-spatial}
\setlength{\tabcolsep}{4pt}
\small
\begin{tabular*}{\linewidth}{@{\extracolsep{\fill}}lcccc@{}}
\toprule
Task & Teacher & \shortstack{Student\\(32 px)} & \shortstack{Student\\(48 px)} & \shortstack{Student\\(64 px)} \\
\midrule
0 & 62.0\%  & 16.0\% & 38.0\% & 48.0\% \\
1 & 96.0\%  & 58.0\% & 52.0\% & 86.0\% \\
2 & 100.0\% & 58.0\% & 66.0\% & 64.0\% \\
3 & 74.0\%  & 30.0\% & 42.0\% & 40.0\% \\
4 & 90.0\%  & 0.0\%  & 10.0\% & 38.0\% \\
5 & 60.0\%  & 36.0\% & 54.0\% & 60.0\% \\
6 & 94.0\%  & 22.0\% & 34.0\% & 68.0\% \\
7 & 94.0\%  & 38.0\% & 50.0\% & 58.0\% \\
8 & 74.0\%  & 8.0\%  & 62.0\% & 68.0\% \\
9 & 38.0\%  & 10.0\% & 12.0\% & 26.0\% \\
\midrule
Macro mean & 78.2\% & 27.6\% & 42.0\% & 55.6\% \\
\bottomrule
\end{tabular*}

\end{table}

\FloatBarrier
\section{Additional multi-seed RNN evaluation}
\label{app:multiseed}

We evaluate the full-frame RNN baseline, fixed-width GlimpseBC, and annealed GlimpseBC across multiple training seeds. All three methods use the RNN policy with regression. Both GlimpseBC variants learn moving fixations and use a $32\times32$ deployment crop. We use the same evaluation metrics as in the main experiments and report each run separately on a percentage scale. 

\subsection{Push-T}

We evaluate training seeds 1--3. The baseline uses the default
$84\times84$ random crop of a $96\times96$ source image. Annealed GlimpseBC uses a $48\rightarrow32$ schedule, one of the candidates in Table~\ref{tab:pusht-annealed-validation}.

\begin{table}[!htbp]
\centering
\caption{Push-T normalized peak overlap (\%) for each training seed.}
\label{tab:multiseed_pusht}
\setlength{\tabcolsep}{4pt}
\small

\begin{tabular*}{\linewidth}{@{\extracolsep{\fill}}rrrr@{}}
\toprule
Seed & \shortstack{Full-frame\\RNN} & GlimpseBC & \shortstack{Annealed\\GlimpseBC} \\
\midrule
1 & 85.68 & 50.95 & 70.04 \\
2 & 84.25 & 53.96 & 60.01 \\
3 & 83.03 & 52.13 & 59.61 \\
\bottomrule
\end{tabular*}

\end{table}

Annealing improves overlap over fixed-width GlimpseBC for all three
seeds, while the full-frame baseline achieves the highest overlap in
each run.

\subsection{RoboMimic}

We evaluate Can, Lift, Square, and Tool Hang with training seeds 0--3.
The baseline uses full $84\times84$ images, and annealed GlimpseBC uses
an $84\rightarrow32$ schedule, matching the 32-pixel setting in
Table~\ref{tab:robomimic-annealed-validation}.

\begin{table}[!htbp]
\centering
\caption{RoboMimic success rates (\%) for each task and training seed. Both GlimpseBC variants use 32-pixel deployment crops; annealing starts at 84 pixels.}
\label{tab:multiseed_robomimic}
\setlength{\tabcolsep}{4pt}
\small

\begin{tabular*}{\linewidth}{@{\extracolsep{\fill}}lrrrr@{}}
\toprule
Task & Seed & \shortstack{Full-frame\\RNN} & GlimpseBC & \shortstack{Annealed\\GlimpseBC} \\
\midrule
Can & 0 & 80 & 52 & 62 \\
 & 1 & 81 & 43 & 67 \\
 & 2 & 83 & 42 & 66 \\
 & 3 & 82 & 43 & 67 \\
\midrule
Lift & 0 & 99 & 100 & 99 \\
 & 1 & 100 & 100 & 99 \\
 & 2 & 100 & 98 & 99 \\
 & 3 & 99 & 99 & 97 \\
\midrule
Square & 0 & 70 & 20 & 39 \\
 & 1 & 72 & 45 & 45 \\
 & 2 & 79 & 68 & 16 \\
 & 3 & 75 & 22 & 39 \\
\midrule
Tool Hang & 0 & 9 & 10 & 6 \\
 & 1 & 5 & 12 & 7 \\
 & 2 & 6 & 14 & 13 \\
 & 3 & 10 & 11 & 2 \\
\bottomrule
\end{tabular*}

\end{table}

Annealing improves Can success over fixed-width GlimpseBC for every
seed. All three methods achieve at least 97\% success on Lift. Results
on Square vary across seeds, and Tool Hang success remains low for all
three methods.

\subsection{LIBERO-Spatial}

We evaluate all ten tasks with training seeds 1--3. The baseline uses
full $128\times128$ images, and annealed GlimpseBC uses a $64\rightarrow32$ schedule for every task. This matches the selected schedule for task 3 in the main experiments. Tasks 1 and 2 instead
selected $96\rightarrow32$. The other seven tasks extend the annealing evaluation beyond the main experiments.

\begin{table}[!htbp]
\centering
\caption{LIBERO-Spatial success rates (\%) for each task and training seed. Both GlimpseBC variants use 32-pixel deployment crops; annealing starts at 64 pixels.}
\label{tab:multiseed_libero_tasks}
\setlength{\tabcolsep}{4pt}
\small

\begin{tabular*}{\linewidth}{@{\extracolsep{\fill}}lrrrr@{}}
\toprule
Task & Seed & \shortstack{Full-frame\\RNN} & GlimpseBC & \shortstack{Annealed\\GlimpseBC} \\
\midrule
0 & 1 & 84 & 8 & 86 \\
 & 2 & 64 & 30 & 42 \\
 & 3 & 60 & 2 & 46 \\
\midrule
1 & 1 & 54 & 0 & 0 \\
 & 2 & 36 & 58 & 0 \\
 & 3 & 38 & 20 & 80 \\
\midrule
2 & 1 & 82 & 34 & 2 \\
 & 2 & 92 & 90 & 24 \\
 & 3 & 94 & 64 & 62 \\
\midrule
3 & 1 & 70 & 64 & 4 \\
 & 2 & 78 & 14 & 84 \\
 & 3 & 86 & 30 & 66 \\
\midrule
4 & 1 & 70 & 0 & 4 \\
 & 2 & 60 & 0 & 4 \\
 & 3 & 68 & 0 & 2 \\
\midrule
5 & 1 & 66 & 14 & 70 \\
 & 2 & 72 & 46 & 56 \\
 & 3 & 80 & 56 & 60 \\
\midrule
6 & 1 & 70 & 0 & 56 \\
 & 2 & 66 & 42 & 54 \\
 & 3 & 64 & 60 & 54 \\
\midrule
7 & 1 & 54 & 0 & 10 \\
 & 2 & 52 & 0 & 6 \\
 & 3 & 66 & 0 & 12 \\
\midrule
8 & 1 & 58 & 52 & 78 \\
 & 2 & 60 & 60 & 56 \\
 & 3 & 24 & 58 & 56 \\
\midrule
9 & 1 & 66 & 2 & 0 \\
 & 2 & 70 & 4 & 0 \\
 & 3 & 58 & 0 & 28 \\
\bottomrule
\end{tabular*}

\end{table}
\end{document}